\documentclass[letterpaper, journal]{IEEEtran}
\usepackage{kotex}
\usepackage{amssymb}
\usepackage{amsmath,amsfonts}
\usepackage{algorithm}
\usepackage{array}
\usepackage[caption=false,font=normalsize,labelfont=sf,textfont=sf]{subfig}
\usepackage{textcomp}
\usepackage{stfloats}
\usepackage{url}
\usepackage{verbatim}
\usepackage{graphicx}
\usepackage{cite}
\usepackage{multirow}
\usepackage{booktabs}
\usepackage{xcolor}
\usepackage{algpseudocode}

\usepackage[hidelinks]{hyperref} 

\newcommand{\ours}{PhysBridge}
\newcommand{\mb}[1]{\mathbf{#1}}

\floatname{algorithm}{Algorithm}

\title{\LARGE \bf
PhysBridge: Learning Humanoid Skill Transitions to Target Motion States
}

\author{%
Jeong tae Lee$^{1}$,
Seokju Lee$^{1}$,
Jeonghyeok Lim$^{1}$,
Doo-Yeol Koh$^{2}$,
and Kyung-Soo Kim$^{1}$%
\thanks{This work has been submitted to the IEEE for possible publication.
Copyright may be transferred without notice, after which this version may no longer be accessible.}
\thanks{$^{1}$Jeong tae Lee, Seokju Lee, Jeonghyeok Lim, and Kyung-Soo Kim
are with the Mechatronics, Systems and Control Lab (MSC Lab),
Department of Mechanical Engineering,
Korea Advanced Institute of Science and Technology (KAIST),
Yuseong-gu, Daejeon 34141, Republic of Korea
(e-mail: \{\texttt{us03316, dltjrwn0322, henricus0973, kyungsookim}\}@kaist.ac.kr).}
\thanks{$^{2}$Doo-Yeol Koh is with the
Korea Institute of Machinery \& Materials (KIMM),
Daejeon 34103, Republic of Korea(e-mail: \texttt{dyk@kimm.re.kr}).}
\thanks{\textit{Corresponding author: Kyung-Soo Kim}
(e-mail: \texttt{kyungsookim@kaist.ac.kr}).}
\thanks{Project Page: \url{https://us03316-1.github.io/physbridge/}}
}%

\begin{document}

\maketitle
\thispagestyle{empty}
\pagestyle{empty}

\begin{abstract}
To execute multiple skills seamlessly, humanoid robots must be able to enter the next skill not only at its initial frame but also at arbitrary phases, such as the flight phase of a jump. This requires a bridge, a transition motion connecting two skills. However, existing motion in-betweening methods generate kinematically plausible motions without considering whether the robot can actually execute them. We propose \ours{}, which learns a bridge generator from simulated execution outcomes without inter-skill transition data. \ours{} combines a flow-matching bridge generator with a physics-based tracker and uses successfully executed bridges as training data for the generator. For transitions with sparse successes, we increase successful samples by adding candidates whose bridge ends are inpainted with the motion preceding the target entry phase, while failed executions are relabeled with the states actually reached by the robot and used for training. The generator and tracker are trained alternately to improve both models. In Unitree G1 simulations, \ours{} achieved higher transition success rates than existing methods, reaching 87.0\% on jump-entry transitions, where baselines remained at or below 12\% and reward-weighted generator fine-tuning reached 50.3\%. \ours{} also maintained its performance in a different simulator and performed diverse transitions, including jumps, on a physical G1 robot.

\end{abstract}



\section{Introduction}
\label{section:intro}

To operate effectively in real-world environments, humanoid robots must not only perform individual skills but also transition between them as needed. Tasks such as traversing obstacles or handling a moving ball involve sequences of skills, including walking, running, jumping, and kicking, whose selection and timing are determined during execution by environmental conditions and commands. Therefore, to use diverse skills in practical tasks, humanoids require both stable individual skill execution and the ability to transition between skills. Individual skill execution has advanced considerably through reinforcement learning (RL)~\cite{schulman2017ppo}-based motion tracking. By retargeting human motions to humanoid joint structures and body proportions~\cite{araujo2025gmr} and training a motion tracking policy (hereafter, tracker) to follow the retargeted references through motion imitation in physics simulation~\cite{peng2018deepmimic, peng2021amp, luo2023phc, luo2024pulse}, humanoid robots can reliably reproduce diverse skills~\cite{he2024h2o, he2024omnih2o, cheng2024exbody, he2025asap, chen2025gmt, liao2025beyondmimic}. However, these studies focus on accurately reproducing individual motion clips, leaving inter-skill transitions an open problem.

Since motion clips typically begin with a nearly static preparatory pose, restricting entry into the next skill to its initial frame requires the robot to pass through this pose and execute each subsequent skill from its beginning. To continue directly into the desired motion, the robot must also be able to enter a skill at a specified phase. Without transition data connecting the two skills, a new transition segment must be generated, which we refer to as a \emph{bridge}. Bridge generation differs from simple pose interpolation. For example, when transitioning from running to the flight phase of a jump, the robot must not only reach the target pose but also execute the required preparatory motion within the bridge. Since the target phase requires specific velocities, contact states, and momentum, geometric continuity between motions does not guarantee that the robot can attain the required state within a limited time under dynamic and actuation constraints. Thus, a kinematically plausible connection is not necessarily a dynamically feasible bridge.

Nevertheless, existing approaches to connecting motions have primarily focused on kinematic plausibility. Motion in-betweening methods developed for character animation~\cite{harvey2020rmi, qin2022twostage, cohan2024condmdi, tevet2023mdm} learn to generate intermediate frames between given start and end keyframes, while motion matching~\cite{holden2020lmm} retrieves and connects frames from a motion database that best match the current pose and desired future trajectory. These methods produce natural and continuous transitions but evaluate their quality only in kinematic space, without considering whether the robot can execute the generated motions. Consequently, a kinematically plausible bridge may lack the momentum required by the target phase or contain physical artifacts such as foot sliding, which may prevent the tracker from reaching the target state. Moreover, motion matching can only reuse connections that already exist in the database and therefore cannot generate novel transitions.

To address these limitations, several studies incorporate physics simulation into motion generation. PhysDiff~\cite{yuan2023physdiff} corrects diffusion-generated motions at intermediate denoising steps toward motions executable in physics simulation, while CLoSD~\cite{tevet2025closd} repeatedly generates short motion segments, executes them in simulation, and conditions subsequent generation on the achieved state. Both methods improve motion executability through simulation but do not use execution outcomes to train the generator itself. Another study combining a motion generator and a tracker~\cite{zhang2026wholebody} further trains only the tracker on generated motions while keeping the generator fixed. Consequently, the tendency of the generator to produce dynamically infeasible bridges is not corrected through training. Since the preparatory motion required by the target phase must occur within the bridge, tracker adaptation alone can hardly compensate when the generator fails to produce bridges containing this motion.

%

Addressing this problem requires incorporating simulated execution outcomes directly into the training of the bridge generator (hereafter, generator). A common approach is to fine-tune generative models using rewards or preferences~\cite{black2024ddpo, wallace2024diffusiondpo}. Recently, Generate, Track, Improve (GTI)~\cite{olkin2026gti} combined a flow-matching~\cite{lipman2023flow} motion generator with a tracker and fine-tuned the generator through off-policy RL based on advantage-weighted regression (AWR), improving terrain adaptation and skill selection for humanoids. These methods evaluate each sample's execution outcome using a scalar reward and improve the generator by increasing the likelihood of high-reward samples. However, because these methods only reweight plans that the current generator already produces, they struggle to provide correct training targets for transitions with few executable plans, such as entry into the flight phase of a jump.

%

We propose \ours{}, a bridge generation framework that improves the generator using simulated execution outcomes as training data without inter-skill transition data. \ours{} consists of a flow-matching bridge generator and a physics-based tracker, with the key idea of constructing flow matching training pairs directly from execution outcomes. First, to obtain successful candidates, we generate additional bridges (hereafter, inpainted bridges) by inpainting~\cite{tevet2023mdm} motion preceding the target entry phase into the end of the bridge and use successful candidates for training. Second, we relabel the goal conditions of executed bridges with the states achieved by the robot~\cite{andrychowicz2017hindsight, ghosh2019learning}. This provides learning signals from fall-free executions even when the original goal is missed. Furthermore, since bridge feasibility depends on the capabilities of the tracker, we train the generator and tracker alternately. Our main contributions are as follows.

\begin{itemize}
\item We formulate the problem of generating dynamically feasible bridges from the end of one skill to an arbitrary entry phase of another without pre-collected inter-skill transition data, and propose a framework combining a flow-matching generator with a physics-based tracker.

\item We propose a generator training method that expands successful candidates through inpainting-based exploration and exploits failed executions through hindsight relabeling of achieved states.

\item We alternately train the generator and tracker using execution outcomes to jointly improve both models and expand the range of executable transitions.
\end{itemize}

\section{Problem Formulation}
\label{section:problem}

The motion dataset $\mathcal{D}$ consists of individual human motion clips retargeted to the G1 humanoid~\cite{araujo2025gmr}. Each clip represents a single skill, such as walking, running, or kicking, and contains neither inter-skill transitions nor ground-truth bridge trajectories. All motions are represented by frames $\mb{x}_n$ sampled at $\Delta t=0.06$\,s, each containing root height and orientation, linear and angular velocities, foot contact states, and the angles and angular velocities of the 29 joints.

Let A denote the current skill and B the target skill. The transition begins at the last frame of A, $\mb{x}^{A}_{0}$. The last four frames of A, $\mb{x}^{A}_{-3:0}$, and the entry frame of B, $\mb{x}^{B}_{0}$, constitute the condition $\mb{c}=(\mb{x}^{A}_{-3:0},\mb{x}^{B}_{0})$. We denote the entry frame by B$_0$ and index the frames of B relative to this frame. Since B$_0$ can be selected at either the initial frame or an intermediate phase, it may involve various root velocities and foot contacts.

Given Gaussian noise $\boldsymbol{\epsilon}$, the generator produces a $T=24$-frame (1.44\,s) bridge $\mb{y}=G_\theta(\boldsymbol{\epsilon},\mb{c})$ connecting $\mb{x}^{A}_{0}$ to B$_0$. The entire skill B is aligned with the bridge endpoint through yaw rotation and horizontal translation, yielding $\tilde{\mb{x}}^{B}$. The tracker $\pi$ follows the resulting reference plan (hereafter, plan):
\begin{equation}
\mathcal{C}_\theta = \big[\,\mb{x}^{A}_{\le 0},\ \mb{y},\ \tilde{\mb{x}}^{B}_{0:L_B}\,\big]
\label{eq:chain}
\end{equation}
where $L_B$ is the index of the last frame of B.

A transition succeeds ($S=1$) if the tracker reaches B$_0$ within prescribed error thresholds (Section~\ref{sec:method-tracker}) and subsequently tracks B to completion without falling. Our objective is to jointly obtain physically executable bridges and a tracker capable of following them by maximizing the transition success probability:
\begin{equation}
\max_{\theta,\,\pi}\ \mathbb{E}_{\mb{c},\,\boldsymbol{\epsilon}}\big[\,P(S=1 \mid \mathcal{C}_\theta, \pi)\,\big]
\label{eq:objective}
\end{equation}

\begin{figure*}[t]
    \includegraphics[width=0.96\linewidth]{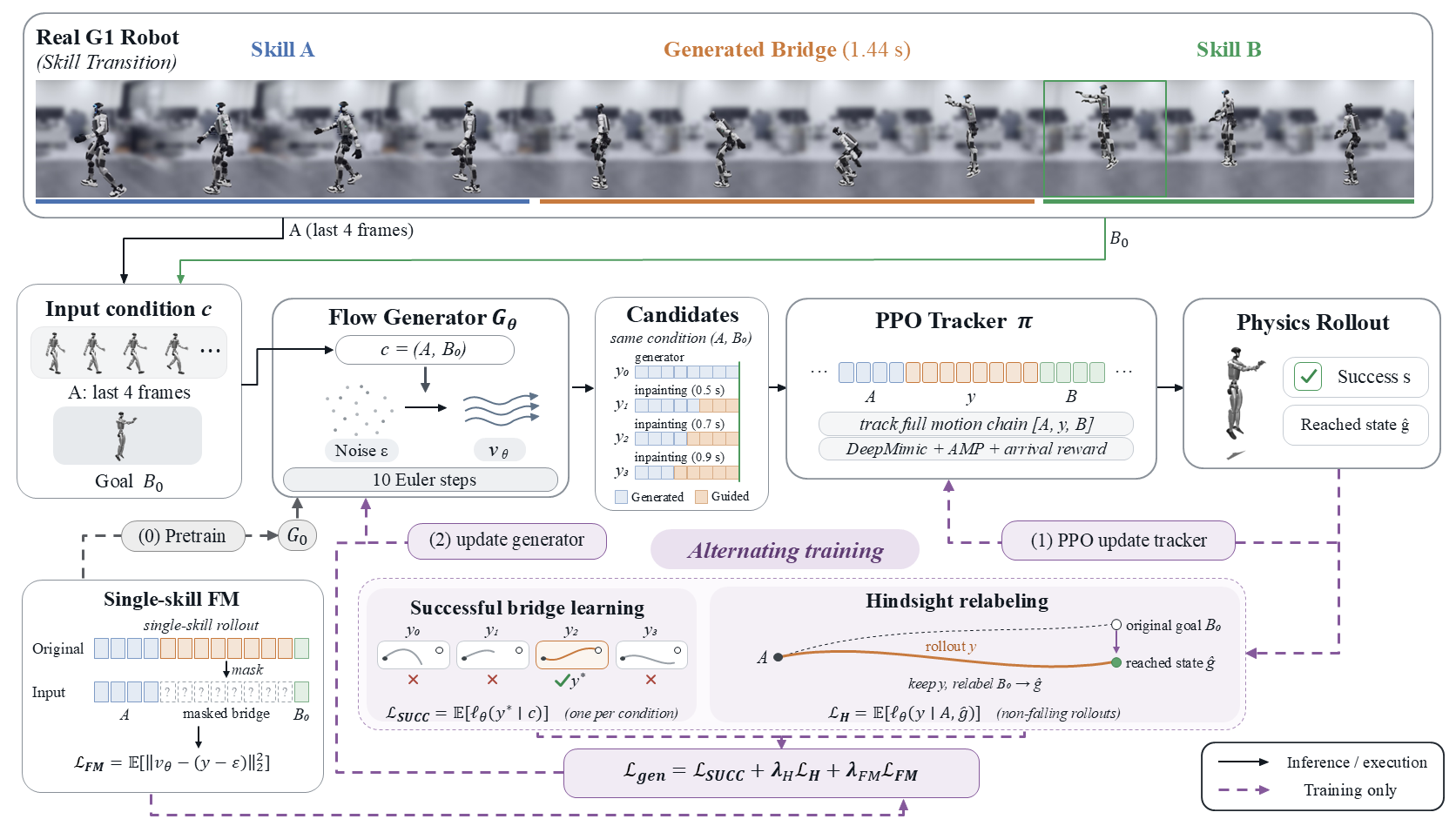}
    \centering
    \caption{Overview of \ours{}. The tracker executes generated and inpainted bridges. Successful samples and samples relabeled with achieved states serve as flow matching training data for the generator.}
    \label{fig:overview}
\end{figure*}

\section{Method}
\label{section:method}

To generate physically executable bridges without inter-skill transition data, \ours{} combines a generator trained on single-skill motions with physics simulation (Fig.~\ref{fig:overview}). The tracker executes generated and inpainted bridges, and the resulting outcomes are used to train the generator (Section~\ref{sec:method-update}). Alternating this process with tracker training jointly improves the bridges and the tracker (Section~\ref{sec:method-alt}).


\subsection{Flow-Matching-Based Bridge Generation}
\label{sec:method-flow}

Retargeted trajectories conform to the robot's kinematic structure but do not necessarily satisfy contact and dynamic constraints. We therefore train a base tracker to follow individual skill references in physics simulation and use the resulting rollouts $\mathcal{D}_{\text{roll}}$ as training data for the generator. We extract contiguous motion segments from each rollout and train the generator to reconstruct masked intermediate segments using the same conditioning scheme as at inference.

Each frame is represented by one root node and 29 joint nodes with 16 channels each. The root node encodes pelvis height, orientation (6D), linear and angular velocities, and contact states. Joint nodes encode joint angles and angular velocities, and foot nodes also encode contacts.

The generator parameterizes the velocity field $v_\theta$ using a six-layer Transformer with a hidden dimension of 256, treating frames and joint nodes as tokens and attending to the condition $\mb{c}=(\mb{x}^{A}_{-3:0},\mb{x}^{B}_0)$ through cross-attention.

The generator is trained on $\mathcal{D}_{\text{roll}}$ for 20k steps using conditional flow matching~\cite{lipman2023flow}. Given a target bridge $\mb{y}$ and Gaussian noise $\boldsymbol{\epsilon}\sim\mathcal{N}(\mb{0},\mb{I})$, the generator learns to predict the target velocity $\mb{y}-\boldsymbol{\epsilon}$ along the interpolation path $\mb{z}_\tau=(1-\tau)\boldsymbol{\epsilon}+\tau\mb{y}$:
\begin{equation}
\mathcal{L}_{\text{FM}}=
\mathbb{E}_{\tau,\boldsymbol{\epsilon},(\mb{y},\mb{c})}\left[
\left\|v_\theta(\mb{z}_\tau,\tau,\mb{c})-
(\mb{y}-\boldsymbol{\epsilon})\right\|_2^2
\right].
\label{eq:fm_bridge}
\end{equation}
We denote the loss in Eq.~(\ref{eq:fm_bridge}) for a sample $(\mb{y},\mb{c})$ by $\ell_\theta(\mb{y}\mid\mb{c})$.

During transition generation, the condition combines motion contexts from two different skills A and B. The bridge is obtained by integrating the learned velocity field from Gaussian noise $\boldsymbol{\epsilon}$ using 10 Euler steps. We denote this process by $G_\theta(\boldsymbol{\epsilon},\mb{c})$ and the pretrained generator by $G_{\theta_0}$. B is aligned with the endpoint of the position trajectory recovered by integrating root velocities, forming the plan in Eq.~(\ref{eq:chain}).

\subsection{Tracker}
\label{sec:method-tracker}

The plan in Eq.~(\ref{eq:chain}) is executed by a whole-body tracker trained using PPO~\cite{schulman2017ppo} with equally weighted DeepMimic~\cite{peng2018deepmimic} tracking and AMP~\cite{peng2021amp} style rewards. The tracker receives proprioceptive observation history and reference motions as input and outputs joint position targets for PD control. The policy and value function are parameterized by MLPs (1024-1024-512-512). The base tracker is trained on AMASS~\cite{mahmood2019amass} clips selected to cover locomotion and whole-body motions. It is further trained on bridges generated by $G_{\theta_0}$ to obtain the initial tracker $\pi^{(0)}$.

The arrival error $\mb{e}=(e_1,e_2,e_3)$ comprises the mean pelvis-relative body position error, pelvis height error, and pelvis velocity error at the scheduled time of B$_0$, with respective thresholds ${\boldsymbol{\delta}}=(0.06\,\text{m},\,0.05\,\text{m},\,0.5\,\text{m/s})$. For bridge tracking, the arrival reward $r_{\text{arr}}=\exp\!\big(-\sum_j (e_j/{\delta_j})^2\big)$ is used in addition to the tracking reward. A transition succeeds ($S=1$) if $e_j\le{\delta_j}$ for all $j$ and the robot remains fall-free until the last frame of B. Executions are terminated early as failures if the robot falls or deviates from the plan by over 0.7\,m.

\subsection{Generator Update from Execution Outcomes}
\label{sec:method-update}

The generator is further trained using bridges executed in simulation as flow matching targets. These targets are constructed in two ways: successful-bridge training, which uses successful bridges as targets for their original conditions, and hindsight relabeling, which uses bridges as targets conditioned on the states achieved by the robot.

\subsubsection{Candidate Bridges and Execution}
\label{sec:method-candidates}
At each round $r$, we randomly sample $N_c$ transition conditions from the training skill pairs and generate $K$ candidate bridges $\mb{y}_{i,k}$ for each condition $i$. The first candidate ($k=0$) is the generator bridge $G_\theta(\boldsymbol{\epsilon},\mb{c}_i)$, while the remaining candidates are inpainted bridges for exploration. Inpainted bridges are generated using the same condition $\mb{c}_i$, with selected channels within the final $L_k$ seconds overwritten at each Euler step using the motion of B preceding B$_0$:
\begin{equation}
\mb{z}_{\tau} \leftarrow \mb{M}_{i,k}\odot\big((1-\tau)\boldsymbol{\epsilon}+\tau\,\bar{\mb{x}}^{B}_{i}\big)+(\mb{1}-\mb{M}_{i,k})\odot\mb{z}_{\tau}
\label{eq:inpaint}
\end{equation}
where $\bar{\mb{x}}^{B}_{i}$ denotes the motion preceding B$_0$ aligned with the bridge endpoint, and $\mb{M}_{i,k}$ is a binary mask specifying the channels to overwrite within the final $L_k$ seconds (root height, orientation, angular velocity, joint states, and foot contacts). The overwritten sample at the final step ($\tau=1$) defines $\mb{y}_{i,k}$, with $K=4$ and $L_k\in\{0.5,\,0.7,\,0.9\}$\,s (Table~\ref{tab:hyper}). Each candidate is executed by the current tracker $\pi^{(r)}$ to obtain its success indicator $s_{i,k}$. For executions that continue until the scheduled time of B$_0$, the achieved state $\hat{\mb{g}}_{i,k}$ is expressed in the same representation as the goal condition.

\subsubsection{Successful-Bridge Training}
\label{sec:method-success}
For condition $i$, we select $k_i^\star=0$ if the generator bridge ($k=0$) succeeds; otherwise, we select the successful inpainted bridge with the smallest arrival error $\sum_j (e_j/{\delta_j})^2$. Let $\mathcal{I}$ denote the set of conditions with at least one successful bridge. The loss is defined as
\begin{equation}
\mathcal{L}_{\text{succ}}=\frac{1}{|\mathcal{I}|}\sum_{i\in\mathcal{I}}\ell_\theta\big(\mb{y}_{i,k_i^\star}\mid\mb{c}_i\big)
\label{eq:success}
\end{equation}

\begin{algorithm}[t]
\caption{Alternating training}
\label{alg:alt}
\begin{algorithmic}[1]
\Require pretrained generator $G_{\theta_0}$, initial tracker $\pi^{(0)}$, single-skill rollouts $\mathcal{D}_{\text{roll}}$
\For{$r=1,\dots,R$}
  \State Sample $N_c$ conditions $\{\mb{c}_i\}$ from skill pairs
  \State $\mb{y}_{i,0}\gets G_\theta(\boldsymbol{\epsilon},\mb{c}_i)$, $\mb{y}_{i,1:K-1}\gets$ Eq.~(\ref{eq:inpaint}) for all $i$
\State $\pi^{(r-1)}\rightarrow\pi^{(r)}$ with
$N_{\text{PPO}}$ PPO iterations using $\{\mb{y}_{i,k}\}$
  \State $(s_{i,k},\hat{\mb{g}}_{i,k})\gets$ \Call{Rollout}{$\pi^{(r)},\mb{y}_{i,k}$} for all $i,k$
  \State $\mathcal{P}_{\text{succ}}\gets\{(\mb{c}_i,\mb{y}_{i,k_i^\star})\}_{i\in\mathcal{I}}$ \Comment{Eq.~(\ref{eq:success})}
  \State $\mathcal{P}_{\text{H}}\gets\{((\mb{x}^{A}_{-3:0,i},\hat{\mb{g}}_{i,k}),\mb{y}_{i,k})\}_{(i,k)\in\mathcal{J}}$ \Comment{Eq.~(\ref{eq:hindsight})}
  \State Update $\theta$ for $N_G$ steps with $\nabla_\theta \mathcal{L}_{\text{gen}}$ on $\mathcal{P}_{\text{succ}}$, $\mathcal{P}_{\text{H}}$, $\mathcal{D}_{\text{roll}}$
\EndFor
\State \Return $G_\theta$, $\pi^{(R)}$
\end{algorithmic}
\end{algorithm}

\subsubsection{Hindsight Relabeling}
\label{sec:method-hindsight}
Successful-bridge training discards failed executions. Following goal relabeling in goal-conditioned learning~\cite{andrychowicz2017hindsight,ghosh2019learning}, hindsight relabeling exploits failed executions by replacing their original goals with the states achieved by the robot. Let $\mathcal{J}$ denote the set of executions $(i,k)$ that remain fall-free for 1\,s after B$_0$. The loss is defined as
\begin{equation}
\mathcal{L}_{\text{H}}=\frac{1}{|\mathcal{J}|}\sum_{(i,k)\in\mathcal{J}}\ell_\theta\big(\mb{y}_{i,k}\ \big|\ (\mb{x}^{A}_{-3:0,i},\,\hat{\mb{g}}_{i,k})\big)
\label{eq:hindsight}
\end{equation}

Each relabeled training pair uses the achieved state as the condition and the reference bridge $\mb{y}$ that produced it as the training target. By using the reference bridge rather than the realized trajectory, the generator learns bridges that reach specified states when executed by the current tracker $\pi^{(r)}$. Relabeling thus yields training pairs near the target even for transitions with sparse successes. As rounds progress, achieved states approach more challenging goals and in turn become new training pairs, gradually expanding the range of goals for which the generator can produce executable bridges.

The generator is trained by combining the two losses with the flow matching loss on $\mathcal{D}_{\text{roll}}$ (Eq.~(\ref{eq:fm_bridge})):

\begin{equation}
\mathcal{L}_{\text{gen}}=\mathcal{L}_{\text{succ}}+\lambda_{\text{H}}\,\mathcal{L}_{\text{H}}+\lambda_{\text{FM}}\,\mathcal{L}_{\text{FM}}
\label{eq:gen_loss}
\end{equation}
$\mathcal{L}_{\text{succ}}$ directly learns from successful bridges to improve the transition success probability in Eq.~(\ref{eq:objective}), while $\mathcal{L}_{\text{H}}$ provides complementary supervision by learning the relationship between bridges and achieved states. $\mathcal{L}_{\text{FM}}$ regularizes the generator toward the original motion distribution, preserving natural transitions between skills.

\subsection{Alternating Training}
\label{sec:method-alt}
Since the generator and tracker provide training data for each other, we train them alternately over $R$ rounds (Algorithm~\ref{alg:alt}). In each round, the generator learns from executions performed by the just-updated tracker and is thus adapted to generate bridges that the current tracker can execute. Conversely, inpainted candidates contain motion preceding B$_0$, allowing the tracker to learn preparatory motions that are difficult to encounter using generator bridges alone. The improved tracker in turn yields more successful bridges for generator training, so both models improve together.

\begin{table}[t]
\caption{Key settings and evaluation transitions}
\label{tab:hyper}
\centering
\footnotesize
\begin{tabular}{@{}lll@{}}
\toprule
\textbf{Category} & \textbf{Item} & \textbf{Value} \\
\midrule
\multirow{3}{*}{Bridge} & Bridge length $T$ & 24 frames \\
 & Candidates per transition $K$ & 4 \\
 & Inpainting duration $L_k$ & 0.5 / 0.7 / 0.9\,s \\
\midrule
\multirow{7}{*}{\shortstack[l]{Alternating\\training}} & Rounds $R$ & 8 \\
 & Transitions per round $N_c$ & 1,290 \\
 & PPO iters per round $N_{\text{PPO}}$ & 500 iter \\
 & Generator steps per round $N_G$ & 300 steps \\
 & Generator learning rate & $10^{-5}$ \\
 & $\lambda_{\text{H}}$ / $\lambda_{\text{FM}}$ & 1.0 / 1.0 \\
 & Initial tracker $\pi^{(0)}$ training & 6,000 iter \\
\midrule
\multirow{6}{*}{\shortstack[l]{Training\\environment}} & Control frequency & 50\,Hz \\
 & Static / dynamic friction & 0.5--1.25 / 0.4--1.0 \\
 & Added torso mass & $-3$\,--\,$+5$\,kg \\
 & Action delay & 0--1 steps \\
 & IMU yaw offset / drift & $\pm3^\circ$ / $\pm0.2^\circ$/s \\
 & Encoder error & $\pm0.01$\,rad \\
\midrule
\multirow{4}{*}{\shortstack[l]{Evaluation\\transitions}} & Among training skills & 4,700 \\
 & Airborne B$_0$ & 625 \\
 & Airborne B$_0$, B is a jump & 300 \\
 & Novel skills & 1,428 \\
\bottomrule
\end{tabular}
\end{table}

\section{Experiments}
\label{section:experiments}

\subsection{Experimental Setup}
\label{sec:exp-setup}
We use the 29-DoF Unitree G1 humanoid, with six wrist joints following the reference motion and the remaining 23 joints controlled by the policy. Training and evaluation are performed in Isaac Lab~\cite{mittal2025isaaclab}, with sim-to-sim evaluation in MuJoCo~\cite{todorov2012mujoco}. The entire alternating training procedure took approximately 20 hours on an RTX 5070 Ti GPU. The generator is trained on 26 AMASS~\cite{mahmood2019amass} motion clips, including walking, running, jumping, and kicking. Transitions involving skills unseen by the generator are evaluated using 11 CMU~\cite{cmumocap} motion clips included only in tracker training. All motions are retargeted to the G1 using GMR~\cite{araujo2025gmr}.

Evaluation is conducted on individual skill transitions, each defined by the current skill A, target skill B, and entry frame B$_0$. Transitions are sampled according to four criteria (Table~\ref{tab:hyper}): \emph{general} (random B$_0$), \emph{airborne entry} (both feet off the ground at B$_0$), \emph{jump entry} (flight phase of a jump), and \emph{novel skill} (A or B unseen by the generator). The evaluation metric is the transition success rate (Section~\ref{sec:method-tracker}), with all methods executing the same transitions once. During evaluation, \ours{} executes only one generator bridge ($k{=}0$), without inpainting. All methods except Direct generate a 1.44\,s bridge; for Direct, the arrival criteria at B$_0$ are evaluated 0.3\,s after the last frame of A.
\begin{table*}[t]
\centering
\caption{\textbf{Transition success rates (\%): comparison and ablation.} Novel skills denote transitions involving CMU skills unseen during generator training. MuJoCo denotes cross-simulator evaluation on general transitions. All methods except Generator-only use 10,000 tracker training iterations. Bold indicates the best result in each column.}
\label{table:main}
\footnotesize
\setlength{\tabcolsep}{6pt}
\begin{tabular}{l ccccc}
\toprule
\multirow{2}{*}{\textbf{Method}}
 & \multicolumn{3}{c}{\textbf{Transitions among training skills}} & \textbf{Novel skill} & \textbf{MuJoCo} \\
\cmidrule(lr){2-4}
 & General $\uparrow$ & Airborne entry $\uparrow$ & Jump entry $\uparrow$ & CMU skills $\uparrow$ & General $\uparrow$ \\
\midrule
\multicolumn{6}{l}{\textit{(a) Comparison with baselines}} \\
Direct                                   & 30.2 & 3.8  & 7.3  & 43.6 & 30.2 \\
LERP                                     & 52.3 & 0.6  & 11.0 & 72.7 & 51.7 \\
CondMDI~\cite{cohan2024condmdi}          & 80.6 & 61.9 & 11.7 & 84.5 & 78.0 \\
\textbf{\ours{}}                         & \textbf{97.7} & \textbf{97.3} & \textbf{87.0} & \textbf{98.1} & \textbf{97.0} \\
\midrule
\multicolumn{6}{l}{\textit{(b) Alternating training}} \\
Tracker-only   & 95.9 & 91.4 & 25.3 & 97.6 & 95.4 \\
Generator-only                           & 95.7 & 90.7 & 44.0 & 93.9 & 94.4 \\
\midrule
\multicolumn{6}{l}{\textit{(c) Learning signal}} \\
Inpaint-only & 92.5 & 93.3 & 63.7 & -- & -- \\
AWR (GTI-style~\cite{olkin2026gti})      & 95.8 & 89.1 & 50.3 & 97.0 & 94.7 \\
w/o inpainted bridges ($K{=}1$)          & 96.0 & 91.8 & 40.7 & 97.4 & 94.7 \\
w/o hindsight relabeling ($\lambda_{\text{H}}{=}0$) & 96.1 & 91.4 & 54.0 & 97.6 & 95.1 \\
\bottomrule
\end{tabular}
\end{table*}


\subsection{Comparison with Baselines}
\label{sec:exp-main}

\textbf{How does the bridge generation method affect execution?} We compare three baseline approaches. Direct tracks B$_0$ without a bridge, requiring the tracker to learn inter-skill transitions itself. LERP connects the last frame of A to B$_0$ through linear interpolation and SLERP, providing only geometric continuity. CondMDI~\cite{cohan2024condmdi}, a representative method for kinematically plausible motion in-betweening, is trained using the same data and conditions as our generator.

As shown in Table~\ref{table:main}(a), \ours{} outperformed the baselines across all evaluation sets, including novel-skill transitions (98.1\%) and MuJoCo (97.0\%). To investigate these performance differences, we categorized failures into premature termination before B$_0$, failure to satisfy the arrival criteria at B$_0$, and post-arrival failure. For Direct, 55.3\% of general transitions failed to satisfy the arrival criteria because, without an intermediate reference trajectory, the reference changes abruptly to the target state and the tracker must establish both the target pose and the required arrival velocity on its own. In contrast, 35.4\% of LERP transitions terminated before B$_0$. Since LERP simply interpolates between two poses without accounting for foot--ground contact, its bridges move the stance feet, with a foot sliding distance approximately twice that of \ours{}. CondMDI rarely terminated before B$_0$ (0.2\%), but 18.1\% of general transitions failed the arrival criteria. When connecting different skills, CondMDI tended not to incorporate sufficient velocity change by the middle of the bridge. For transitions with a pelvis velocity difference of at least 0.5\,m/s between the end of A and B$_0$, 88\% of the initial difference remained at the bridge midpoint (\ours{}: 37\%), concentrating the remaining velocity change near B$_0$. The resulting abrupt motion near the bridge endpoint reduced the successful arrival rate.

\textbf{Why do the baselines fail on airborne and jump entries?} The performance gap between the baselines and \ours{} widened as the state required at B$_0$ became more demanding. For LERP, 93.8\% of airborne-entry transitions terminated before B$_0$, as interpolation raises the pelvis linearly toward B$_0$ without a takeoff motion. CondMDI failed to satisfy the arrival criteria in 37.8\% of airborne entries and 88.0\% of jump entries. In particular, the planned vertical root velocity at takeoff was only 27\% of that required to reach the target height (\ours{}: 70\%), and 83.0\% of CondMDI's jump failures involved insufficient height. In contrast, \ours{} achieved success rates of 97.3\% and 87.0\% on airborne and jump entries, respectively, with no premature termination before B$_0$. These results indicate that geometric continuity or kinematic plausibility alone cannot guarantee executable bridges and that dynamic conditions, including flight dynamics and takeoff velocity, must also be considered.

\begin{figure}[t]
    \centering
    \includegraphics[width=\linewidth]{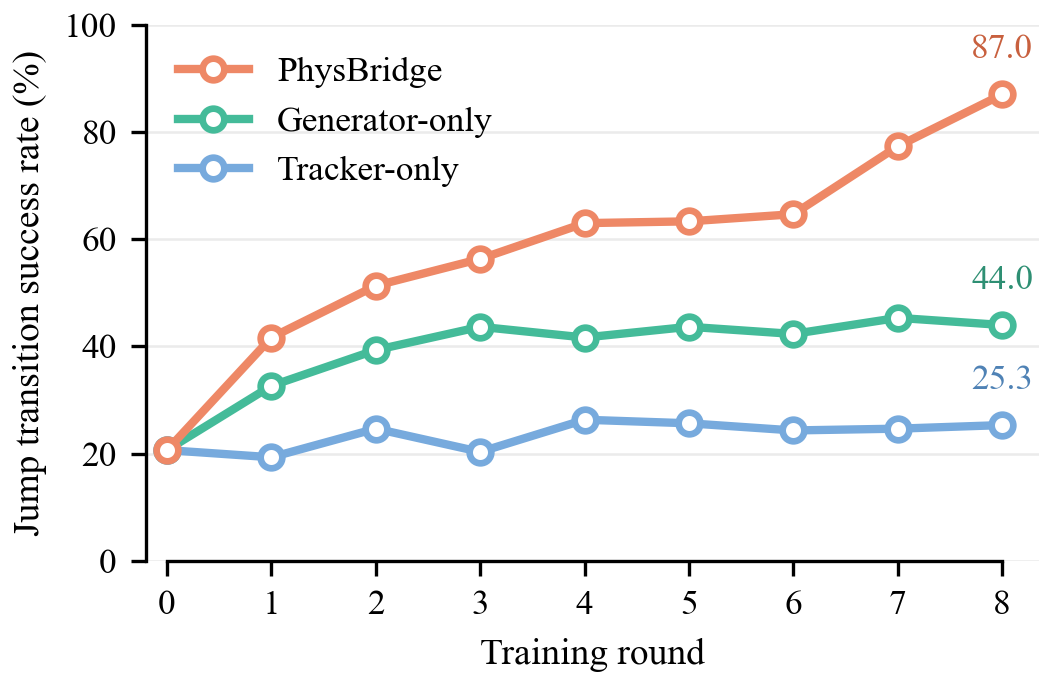}
    \caption{\textbf{Jump-entry success rates over alternating training.} All variants start from the same initial generator and tracker and are evaluated on the same jump-entry transitions. Endpoint values indicate the success rates at round 8.}
    \label{fig:ablation-2}
\end{figure}

\subsection{Ablation}
\label{sec:exp-ablation}

\begin{figure*}[t]
    \centering
    \includegraphics[width=\textwidth]{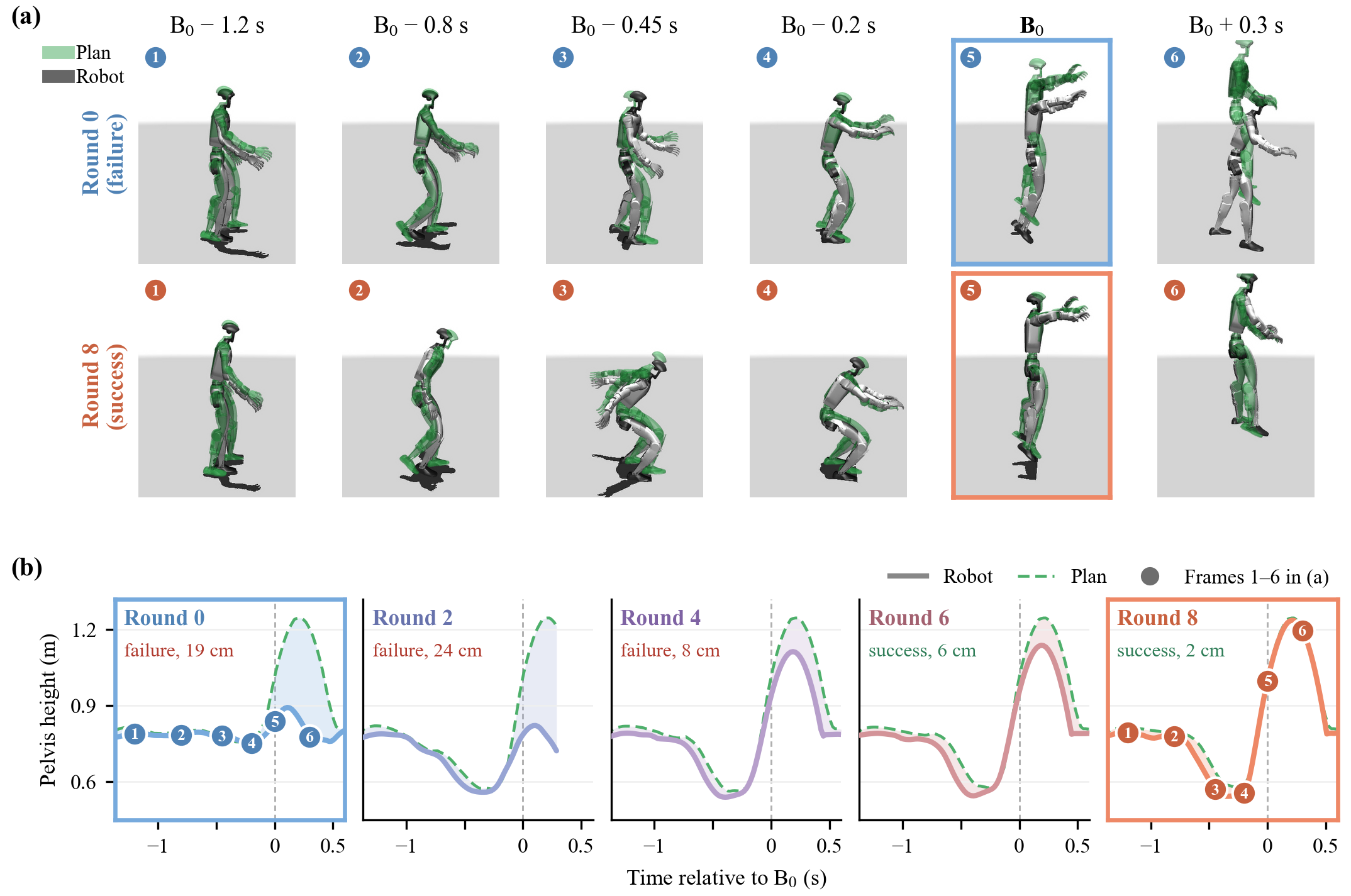}
    \caption{\textbf{Evolution of a high-jump bridge over alternating training.} Walk-to-high-jump transition with B$_0$ in the flight phase after takeoff. (a) Reference plans (translucent green) and simulated robot motions (gray) at rounds 0 (top) and 8 (bottom). Columns indicate time relative to B$_0$, with the framed column corresponding to B$_0$. (b) Pelvis height trajectories across rounds. Dashed lines denote plans, solid lines denote robot motions, and shaded regions indicate their differences. Circled numbers correspond to the snapshots in (a). Later rounds add a crouching motion and reduce the takeoff height discrepancy.}
    \label{fig:loop}
\end{figure*}


\textbf{Should the generator and tracker be updated together?} We compare two variants that update only one model. Tracker-only follows the same tracker training procedure as \ours{} while keeping the generator fixed, whereas Generator-only updates only the generator with the tracker fixed at $\pi^{(0)}$.

As shown in Table~\ref{table:main}(b), Tracker-only and Generator-only achieved jump-entry success rates of 25.3\% and 44.0\%, respectively, substantially below \ours{} (87.0\%). Although Tracker-only repeatedly trains the tracker, it cannot improve the insufficient takeoff motions in the generated bridges, resulting in only a marginal increase from 20.7\% at round 0 to 25.3\% (Fig.~\ref{fig:ablation-2}). Generator-only improved rapidly to 43.7\% by round 3 but subsequently remained between 41.7\% and 45.3\%. This is because the ability to execute the improved bridges does not improve with the tracker fixed at $\pi^{(0)}$, showing that generator updates alone saturate jump-entry performance at a certain level. In contrast, \ours{} improves the generator from execution outcomes and further trains the tracker on improved bridges, achieving 87.0\% success at round 8. We also sampled 354 jump transitions separately from the evaluation sets and excluded conditions similar to the generator-update candidates. On the remaining 145, \ours{} achieved 80.7\% success versus 24.8\% for Tracker-only, indicating that the improvement of the generator is not restricted to the transition conditions used for training.

\textbf{How should execution outcomes be used to train the generator?} We compare three generator update variants. AWR follows GTI~\cite{olkin2026gti} and weights the flow matching loss by the advantage of a reward computed from the arrival error. The variant w/o inpainted bridges executes only one generator bridge per condition ($K{=}1$), while w/o hindsight relabeling uses only successful bridges for execution-driven training ($\lambda_{\text{H}}{=}0$). All variants start from the same initial generator and tracker $(G_{\theta_0},\pi^{(0)})$ as \ours{}. To evaluate the effect of inpainting without generator updates, we execute inpainted bridges from the frozen pretrained generator $G_{\theta_0}$ for each $L_k$ using the final tracker $\pi^{(R)}$ of \ours{} (Inpaint-only). The table reports the highest success rate among the three inpainting durations for each column.

As shown in Table~\ref{table:main}(c), the three variants performed only 1.6--1.9 percentage points below \ours{} on general transitions, but fell far behind on jump entries (40.7--54.0\% vs.\ 87.0\%). Without inpainted bridges, alternative successful bridges are difficult to discover when the initial generator fails to produce motions required for jumping. Among the 277 training jump conditions in the first round, only 23 succeeded using generator bridges alone, whereas including inpainted bridges increased this number to 131. Without hindsight relabeling, conditions in which all candidates fail provide no learning signal. In contrast, AWR incorporates failed bridges according to their rewards but retains the original goal B$_0$, allowing bridges that fail to reach the goal to contribute to training under that condition. This limitation may account for its jump-entry success rate of 50.3\%. \ours{} instead uses achieved states as new goals, constructing valid training pairs even from failed executions. These results show that, for hard-to-succeed transitions, both exploring executable motions through diverse candidates and converting failed executions into learning signals matched to achieved states are important.

By incorporating the takeoff preparation motion of B, Inpaint-only increased the jump-entry success rate to as high as 63.7\%, compared with 24.0\% when executing bridges from $G_{\theta_0}$ using the same tracker $\pi^{(R)}$. However, success on general transitions decreased from 94.6\% to 88.0--92.5\%, likely due to mismatches between the inpainted B motion and the velocity or position of A. \ours{} outperformed Inpaint-only across all evaluated sets, indicating that inpainting alone is insufficient and generator training is necessary.

\subsection{Evolution of Bridges over Alternating Training}
\label{sec:exp-loop}

\textbf{How does alternating training improve bridge motions?} Fig.~\ref{fig:loop} compares the generated bridges and their executions at rounds 0 and 8 for the walk-to-high-jump transition with B$_0$ in the flight phase immediately after takeoff. At round 0, the bridge directly approached the B$_0$ pose without takeoff preparation, and the robot failed to attain sufficient upward velocity, resulting in a height error of 0.19\,m at B$_0$. In contrast, the round-8 bridge incorporated a crouching motion that lowered the pelvis before B$_0$, enabling the robot to take off, reach B$_0$, and execute the remainder of B. Similar improvements were observed in other high-jump transitions. For 12 transitions entering the run-up or crouching phase of the high jump, where the robot jumps by tracking B after the bridge, the achieved jump height relative to the reference was 37\% for Tracker-only and 92\% for \ours{}. These results indicate that bridges improved through alternating training not only connect target poses but also establish the entry velocities and postures required for the subsequent jump.

\begin{figure*}[t]
    \centering
    \includegraphics[width=\textwidth]{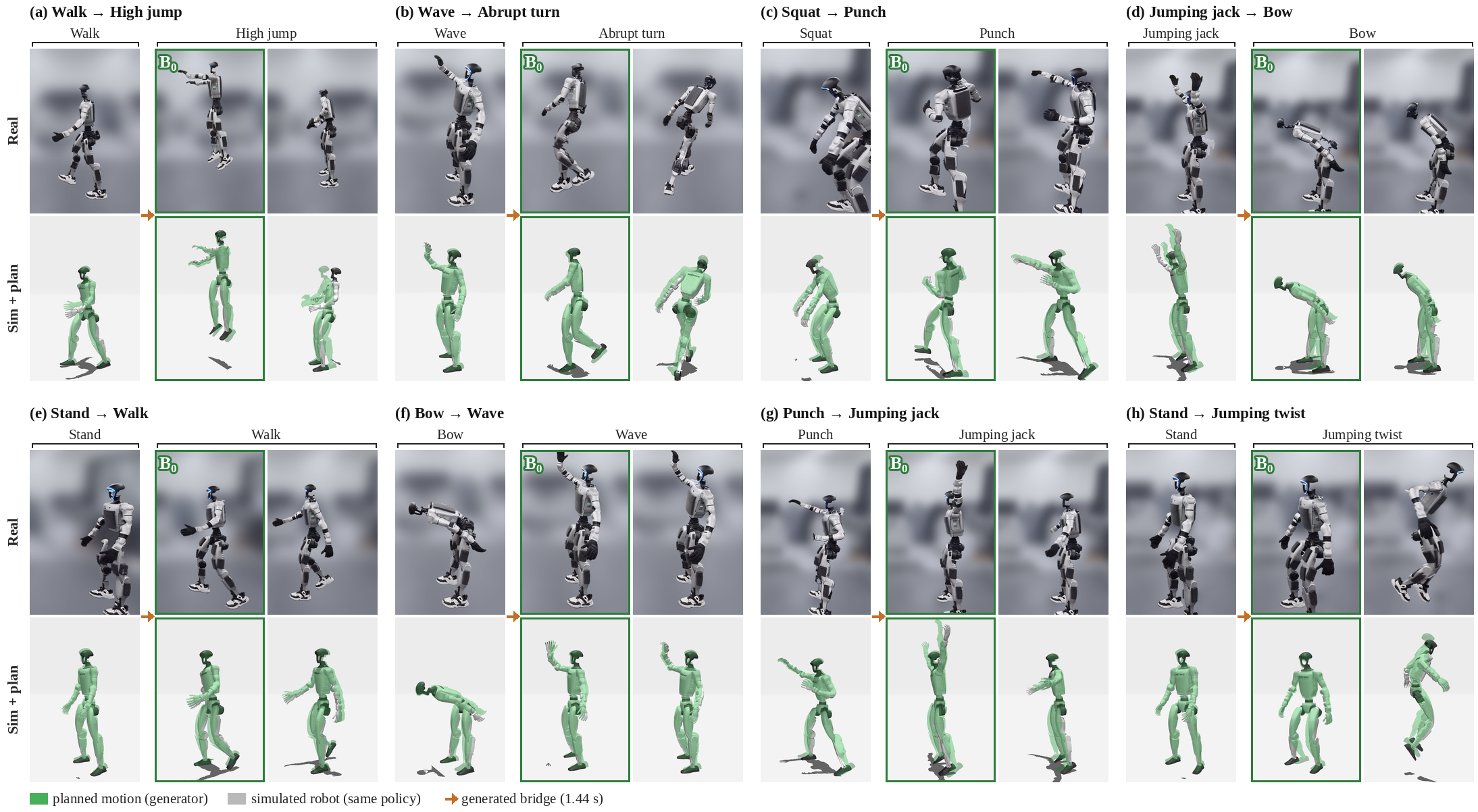}
        \caption{\textbf{Inter-skill transitions on the real robot.} (a)--(h) show eight transitions, with the state at B$_0$ in parentheses. The three columns of each transition show skill A, B$_0$ reached through the bridge (green frame), and the subsequent skill B. Top: physical G1 robot. Bottom: corresponding simulated executions, with reference motions (translucent green) and the robot controlled by the same policy (gray). Orange arrows indicate the generated 1.44\,s bridges.}
    \label{fig:real}
\end{figure*}

\subsection{Real-Robot Experiments}
\label{sec:exp-real}

The simulation-trained tracker is deployed on a physical Unitree G1 without additional training. Since the generator conditions bridge generation on the reference motion of A and B$_0$, bridges can be obtained before execution; for reliable execution, we pre-generate the bridge for each transition. Following the evaluation criteria in Section~\ref{sec:exp-setup}, we select eight transitions covering airborne and jump entries, transitions from stationary to moving states, and large posture changes.

As shown in Fig.~\ref{fig:real}, the robot follows the bridge to enter B$_0$ and continues executing B, with postures at B$_0$ comparable to those obtained using the same policy in simulation. Fig.~\ref{fig:real}(a) shows the walk-to-high-jump transition in Fig.~\ref{fig:loop}, where the physical robot takes off while tracking the bridge and reaches B$_0$ with both feet off the ground, demonstrating that the takeoff motion learned through alternating training establishes the upward velocity required for the subsequent skill on physical hardware. In (h), the robot enters a preparatory pose and subsequently performs a spinning jump. Transitions (b) and (e) require the robot to establish the target velocity within the bridge to enter a turning or walking phase from near rest, while (c), (d), (f), and (g) involve large changes in upper-body and pelvis postures; in all of these, the robot maintains balance and continues into B. These results demonstrate that bridges learned from simulated execution outcomes are executable on physical hardware. Complete executions are provided in the supplementary video.

\section{Conclusion}
\label{section:conclusion}
We presented \ours{}, a framework for generating physically executable bridges for humanoid skill transitions. \ours{} alternately trains a bridge generator and a tracker, with the generator updated using execution outcomes from the tracker. Inpainted bridges provide diverse candidates, while hindsight relabeling exploits failed executions by replacing their original goals with achieved states. In experiments, \ours{} achieved higher transition success rates than existing motion in-betweening methods, particularly on jump-entry transitions, maintained its performance in MuJoCo, and performed diverse transitions, including jumps, on a physical G1 robot. Ablation studies showed that removing inpainted bridges or hindsight relabeling, or training only one of the two models, substantially reduces jump-entry success. These results highlight that kinematically plausible connections alone are insufficient and that bridges must be physically executable.

This work has several limitations. First, the bridge duration (1.44\,s) and entry frame B$_0$ are prescribed, preventing the preparation time and entry phase from adapting to each transition. Second, the generator is conditioned on the reference motion of A rather than the actual robot state. Bridge generation takes approximately 180\,ms on a Jetson Orin, requiring generation to begin before the transition onset for online execution. Consequently, deviations from the reference motion at the transition onset can lead to mismatches between the generated bridge and the actual robot state. Future work will address adaptive bridge durations and entry phase selection, as well as real-time bridge generation on physical hardware.

\bibliographystyle{ieeetr}
\bibliography{ref}

@article{peng2018deepmimic,
  title={{DeepMimic}: Example-guided deep reinforcement learning of physics-based character skills},
  author={Peng, Xue Bin and Abbeel, Pieter and Levine, Sergey and Van de Panne, Michiel},
  journal={ACM Transactions On Graphics (TOG)},
  volume={37},
  number={4},
  pages={1--14},
  year={2018},
  publisher={ACM, New York, NY, USA}
}

@article{peng2021amp,
  title={{AMP}: Adversarial motion priors for stylized physics-based character control},
  author={Peng, Xue Bin and Ma, Ze and Abbeel, Pieter and Levine, Sergey and Kanazawa, Angjoo},
  journal={ACM Transactions on Graphics (ToG)},
  volume={40},
  number={4},
  pages={1--20},
  year={2021},
  publisher={ACM, New York, NY, USA}
}

@inproceedings{luo2023phc,
  title={Perpetual humanoid control for real-time simulated avatars},
  author={Luo, Zhengyi and Cao, Jinkun and Kitani, Kris and Xu, Weipeng and others},
  booktitle={Proceedings of the IEEE/CVF International Conference on Computer Vision},
  pages={10895--10904},
  year={2023}
}

@inproceedings{luo2024pulse,
  title={Universal humanoid motion representations for physics-based control},
  author={Luo, Zhengyi and Cao, Jinkun and Merel, Josh and Winkler, Alexander and Huang, Jing and Kitani, Kris and Xu, Weipeng},
  booktitle={International Conference on Learning Representations},
  volume={2024},
  pages={56766--56782},
  year={2024}
}

@inproceedings{he2024h2o,
  title={Learning human-to-humanoid real-time whole-body teleoperation},
  author={He, Tairan and Luo, Zhengyi and Xiao, Wenli and Zhang, Chong and Kitani, Kris and Liu, Changliu and Shi, Guanya},
  booktitle={2024 IEEE/RSJ International Conference on Intelligent Robots and Systems (IROS)},
  pages={8944--8951},
  year={2024},
  organization={IEEE}
}

@inproceedings{mahmood2019amass,
  title={{AMASS}: Archive of motion capture as surface shapes},
  author={Mahmood, Naureen and Ghorbani, Nima and Troje, Nikolaus F and Pons-Moll, Gerard and Black, Michael J},
  booktitle={Proceedings of the IEEE/CVF international conference on computer vision},
  pages={5442--5451},
  year={2019}
}

@inproceedings{he2024omnih2o,
  title={{OmniH2O}: Universal and Dexterous Human-to-Humanoid Whole-Body Teleoperation and Learning},
  author={Tairan He and Zhengyi Luo and Xialin He and Wenli Xiao and Chong Zhang and Weinan Zhang and Kris Kitani and Changliu Liu and Guanya Shi},
  booktitle={Conference on Robot Learning},
  year={2024},
  url={https://api.semanticscholar.org/CorpusID:270440515}
}

@inproceedings{cheng2024exbody,
  title={Expressive Whole-Body Control for Humanoid Robots},
  author={Xuxin Cheng and Yandong Ji and Junming Chen and Ruihan Yang and Ge Yang and Xiaolong Wang},
  booktitle={Robotics: Science and Systems (RSS)},
  year={2024}
}

@inproceedings{he2025asap,
  title={{ASAP}: Aligning simulation and real-world physics for learning agile humanoid whole-body skills},
  author={He, Tairan and Gao, Jiawei and Xiao, Wenli and Zhang, Yuanhang and Wang, Zi and Wang, Jiashun and Luo, Zhengyi and He, Guanqi and Sobanbab, Nikhil and Pan, Chaoyi and others},
  booktitle={Robotics: Science and Systems (RSS)},
  year={2025}
}

@article{chen2025gmt,
  title={{GMT}: General motion tracking for humanoid whole-body control},
  author={Chen, Zixuan and Ji, Mazeyu and Cheng, Xuxin and Peng, Xuanbin and Peng, Xue Bin and Wang, Xiaolong},
  journal={arXiv preprint arXiv:2506.14770},
  year={2025}
}

@article{liao2025beyondmimic,
  title={{BeyondMimic}: From motion tracking to versatile humanoid control via guided diffusion},
  author={Liao, Qiayuan and Truong, Takara E and Huang, Xiaoyu and Gao, Yuman and Tevet, Guy and Sreenath, Koushil and Liu, C Karen},
  journal={Science Robotics},
  volume={11},
  number={117},
  pages={eadx8924},
  year={2026},
  publisher={American Association for the Advancement of Science}
}

@inproceedings{araujo2025gmr,
  title={Retargeting matters: General motion retargeting for humanoid motion tracking},
  author={Araujo, Joao Pedro and Ze, Yanjie and Xu, Pei and Wu, Jiajun and Liu, C Karen},
  booktitle={2026 IEEE International Conference on Robotics and Automation (ICRA)},
  pages={6097--6104},
  year={2026},
  organization={IEEE}
}

@misc{cmumocap,
  author       = {{Carnegie Mellon University}},
  title        = {{CMU} Graphics Lab Motion Capture Database},
  howpublished = {\url{http://mocap.cs.cmu.edu}}
}

@article{mittal2025isaaclab,
  title={{Isaac Lab}: A {GPU}-accelerated simulation framework for multi-modal robot learning},
  author={Mittal, Mayank and Roth, Pascal and Tigue, James and Richard, Antoine and Zhang, Octi and Du, Peter and Serrano-Munoz, Antonio and Yao, Xinjie and Zurbr{\"u}gg, Ren{\'e} and Rudin, Nikita and others},
  journal={arXiv preprint arXiv:2511.04831},
  year={2025}
}

@INPROCEEDINGS{todorov2012mujoco,
  author={Todorov, Emanuel and Erez, Tom and Tassa, Yuval},
  booktitle={2012 IEEE/RSJ International Conference on Intelligent Robots and Systems}, 
  title={{MuJoCo}: A physics engine for model-based control}, 
  year={2012},
  volume={},
  number={},
  pages={5026--5033},
  doi={10.1109/IROS.2012.6386109}}

@article{harvey2020rmi,
  title={Robust motion in-betweening},
  author={Harvey, F{\'e}lix G and Yurick, Mike and Nowrouzezahrai, Derek and Pal, Christopher},
  journal={ACM Transactions on Graphics (TOG)},
  volume={39},
  number={4},
  note={Art. no. 60},
  year={2020},
  publisher={ACM, New York, NY, USA}
}

@article{qin2022twostage,
  title={Motion in-betweening via two-stage transformers},
  author={Qin, Jia and Zheng, Youyi and Zhou, Kun},
  journal={ACM Transactions on Graphics (TOG)},
  volume={41},
  number={6},
  pages={1--16},
  year={2022},
  publisher={ACM, New York, NY, USA}
}

@inproceedings{cohan2024condmdi,
  title={Flexible motion in-betweening with diffusion models},
  author={Cohan, Setareh and Tevet, Guy and Reda, Daniele and Peng, Xue Bin and Van de Panne, Michiel},
  booktitle={ACM SIGGRAPH 2024 conference papers},
  pages={1--9},
  year={2024}
}

@article{holden2020lmm,
  title={Learned motion matching},
  author={Holden, Daniel and Kanoun, Oussama and Perepichka, Maksym and Popa, Tiberiu},
  journal={ACM Transactions on Graphics (ToG)},
  volume={39},
  number={4},
  note={Art. no. 53},
  year={2020},
  publisher={ACM, New York, NY, USA}
}

@inproceedings{tevet2023mdm,
  title={Human motion diffusion model},
  author={Tevet, Guy and Raab, Sigal and Gordon, Brian and Shafir, Yonatan and Cohen-Or, Daniel and Bermano, Amit H},
  booktitle={International Conference on Learning Representations},
  year={2023}
}

@inproceedings{lipman2023flow,
  title={Flow matching for generative modeling},
  author={Lipman, Yaron and Chen, Ricky TQ and Ben-Hamu, Heli and Nickel, Maximilian and Le, Matt},
  booktitle={International Conference on Learning Representations},
  year={2023}
}

@inproceedings{yuan2023physdiff,
  title={{PhysDiff}: Physics-guided human motion diffusion model},
  author={Yuan, Ye and Song, Jiaming and Iqbal, Umar and Vahdat, Arash and Kautz, Jan},
  booktitle={2023 IEEE/CVF International Conference on Computer Vision (ICCV)},
  pages={15964--15975},
  year={2023},
  organization={IEEE}
}

@inproceedings{tevet2025closd,
  title={{CLoSD}: Closing the loop between simulation and diffusion for multi-task character control},
  author={Tevet, Guy and Raab, Sigal and Cohan, Setareh and Reda, Daniele and Luo, Zhengyi and Peng, Xue Bin and Bermano, Amit and Van de Panne, Michiel},
  booktitle={International Conference on Learning Representations},
  volume={2025},
  pages={46506--46520},
  year={2025}
}

@inproceedings{black2024ddpo,
  title={Training diffusion models with reinforcement learning},
  author={Black, Kevin and Janner, Michael and Du, Yilun and Kostrikov, Ilya and Levine, Sergey},
  booktitle={International Conference on Learning Representations},
  volume={2024},
  pages={4965--4987},
  year={2024}
}

@inproceedings{wallace2024diffusiondpo,
  title={Diffusion model alignment using direct preference optimization},
  author={Wallace, Bram and Dang, Meihua and Rafailov, Rafael and Zhou, Linqi and Lou, Aaron and Purushwalkam, Senthil and Ermon, Stefano and Xiong, Caiming and Joty, Shafiq and Naik, Nikhil},
  booktitle={2024 IEEE/CVF Conference on Computer Vision and Pattern Recognition (CVPR)},
  pages={8228--8238},
  year={2024},
  organization={IEEE}
}

@article{schulman2017ppo,
  title={Proximal policy optimization algorithms},
  author={Schulman, John and Wolski, Filip and Dhariwal, Prafulla and Radford, Alec and Klimov, Oleg},
  journal={arXiv preprint arXiv:1707.06347},
  year={2017}
}

@article{olkin2026gti,
  title   = {{Generate, Track, Improve}: Perceptive Multi-Skill Humanoid Locomotion with {RL}-Fine-Tuned Motion Generators},
  author  = {Olkin, Zachary and Compton, William D. and Ames, Aaron D.},
  journal = {arXiv preprint arXiv:2609.31577},
  year    = {2026}
}

@article{zhang2026wholebody,
  title={Learning whole-body humanoid locomotion via motion generation and motion tracking},
  author={Zhang, Zewei and Wen, Kehan and Xu, Michael and He, Junzhe and Li, Chenhao and Miki, Takahiro and Schwarke, Clemens and Zhang, Chong and Peng, Xue Bin and Hutter, Marco},
  journal={IEEE Robotics and Automation Letters},
  year={2026},
  publisher={IEEE}
}

@article{andrychowicz2017hindsight,
  title={Hindsight experience replay},
  author={Andrychowicz, Marcin and Wolski, Filip and Ray, Alex and Schneider, Jonas and Fong, Rachel and Welinder, Peter and McGrew, Bob and Tobin, Josh and Abbeel, Pieter and Zaremba, Wojciech},
  journal={Advances in neural information processing systems},
  volume={30},
  year={2017}
}

@inproceedings{ghosh2019learning,
  title={Learning to reach goals via iterated supervised learning},
  author={Ghosh, Dibya and Gupta, Abhishek and Reddy, Ashwin and Fu, Justin and Devin, Coline and Eysenbach, Benjamin and Levine, Sergey},
  booktitle={International Conference on Learning Representations},
  year={2021}
}

\end{document}